\documentclass[letterpaper,10pt,conference]{ieeeconf}
\ifdefined\XeTeXversion

\fi
\IEEEoverridecommandlockouts
\usepackage{amsmath,amssymb,graphicx,booktabs}
\title{\LARGE\bf Arm2Body: Cross-Morphology Whole-Body Motion Retargeting\\from Robot Arm Demonstrations}
\author{Zijian Yang$^{1}$ and Jianqin Yin$^{1,*}$%
\thanks{$^{1}$Zijian Yang and Jianqin Yin are with the School of Intelligent Engineering and Automation, Beijing University of Posts and Telecommunications, Beijing, China. Email: {\tt\small 1964596913@qq.com}, {\tt\small jqyin@bupt.edu.cn}.}%
\thanks{$^{*}$Corresponding author.}
}

\newcommand{\arr}{\mathcal{A}}
\begin{document}
\maketitle
\thispagestyle{plain}
\pagestyle{plain}

\normalfont\begin{abstract}
A robot arm demonstration specifies a tool trajectory but leaves the motion of a mobile base, torso and legs undetermined. We present Arm2Body, which predicts the shoulder and trunk motion relative to the tool and fits the resulting whole-body reference using banded temporal inverse kinematics. To separate the effect of moving the workstation from that of the motion generator, we compare methods at both the original layout and a shared, scale-preserving layout adapted to each robot. On 60 held-out demonstrations from 12 known tasks, averaged equally over four robot models, Arm2Body achieves 2.83\,mm mean wrist error at the adapted layout. Position and orientation errors jointly stay within 20\,mm and $5^\circ$ on 97.42\% of operation frames, compared with 86.67\% for a PyRoki trajectory optimizer and 65.56\% for a Mink differential solver. The advantage over PyRoki shrinks from 26.14 to 10.75 percentage points after layout adaptation. On two bipeds, Arm2Body has shorter CPU runtimes and more frames satisfying unloaded support checks, while PyRoki produces smoother joint trajectories. Accurate wrists frequently coexist with missed finger contacts and collisions. Our results establish the accuracy of kinematic motion references and leave grasping and physical execution open.
\end{abstract}

\begin{figure*}[t]
\centering
\includegraphics[width=\textwidth]{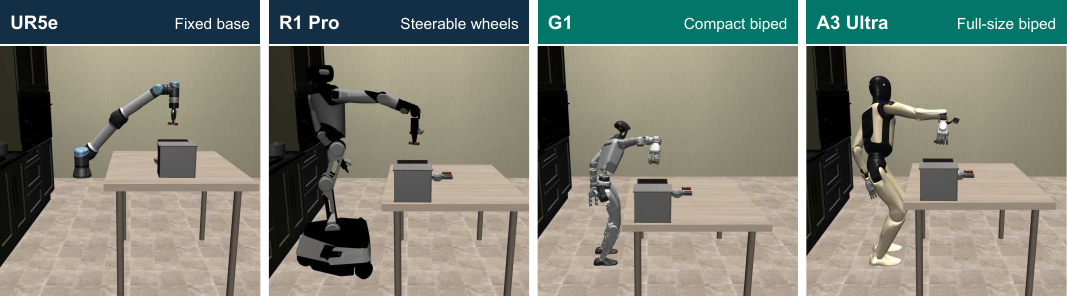}
\caption{The same instant of a Panda drawer demonstration retargeted to four simulated robots at adapted workstations. Table footprints and object sizes are preserved. The UR5e mounting column is hidden in the source model. Poses illustrate motion references only.}
\label{fig:robots}
\end{figure*}

\section{Introduction}
A Panda arm carries an object toward an open drawer. A short humanoid replaying the same tool path may need to lean over the table, while a taller humanoid can keep its torso nearly upright. A wheeled manipulator can reposition its base. Even if their hands follow the same path, these robots need different body motions, and the arm demonstration supplies none of them (Fig.~\ref{fig:robots}).

Two choices determine how well such a transfer works. The first concerns the workspace. Moving the drawer toward the robot or lowering the table changes the reachable portion of the path. The second concerns the motion generator. For the same reachable pose, many combinations of shoulder, trunk and arm motion may exist. A comparison that changes both the workspace and the generator at once cannot tell which change helped.

We compare generators on identical wrist targets within each layout and measure how each generator responds to moving the work surface and interacting objects. On G1, layout adaptation increases wrist arrival by 46.30 percentage points for Arm2Body and 71.96 for PyRoki. A more accessible workspace thus narrows the apparent advantage of the learned system.

We make three contributions. First, we formulate motion completion from a single arm for a fixed manipulator, a steerable mobile manipulator and two bipeds using a common tool-relative shoulder representation. Second, we combine a learned motion proposal with a directed wrist initialization and a banded whole-body sequence solver. We compare this combination with the same temporal solver initialized at rest. Third, we introduce a paired, scale-preserving workstation protocol and quantify how much of the observed advantage remains when every method receives the same adjustment. We evaluate wrist tracking, smoothness and support separately from finger contact and full-path clearance.

\section{Related Work}
\textit{End-effector demonstrations.}
The Universal Manipulation Interface records manipulation with a handheld device \cite{umi}. LEGATO transfers skills across embodiments using a grasping tool \cite{legato}. Whole-Body UMI generates humanoid motion from end-effector motion \cite{wbumi}, making it a close comparison for the missing-body problem. TrajBooster connects trajectory generation with humanoid control \cite{trajbooster}. We study offline reference generation from a robot arm, with an explicit world-frame target and a fixed source clock. A generator conditioned on relative hand motion can reproduce a local displacement while placing it elsewhere in the workspace. We measure both outcomes where relevant.

\textit{Retargeting whole-body motion.}
General Motion Retargeting \cite{gmr} addresses transfer of human motion to humanoids. XRetarget \cite{xretarget} transfers link orientations and foot-contact timing across robots. OmniRetarget \cite{omni} and HOI-Retarget \cite{hoi} emphasize interactions with the scene or objects. Our input lacks source leg orientations, stance timing and a torso trajectory. Body placement is therefore a latent variable even with fully specified wrist motion.

\textit{Kinematic optimization.}
Mink \cite{mink} provides differential IK in MuJoCo, and PyRoki \cite{pyroki} supports trajectory-level kinematic optimization. We instantiate both on the target models. Their performance depends on the objective, constraints and numerical budget. We report the adapters and their costs so that results can be attributed to the tested configurations.

\begin{figure*}[t]
\centering
\includegraphics[width=.99\textwidth]{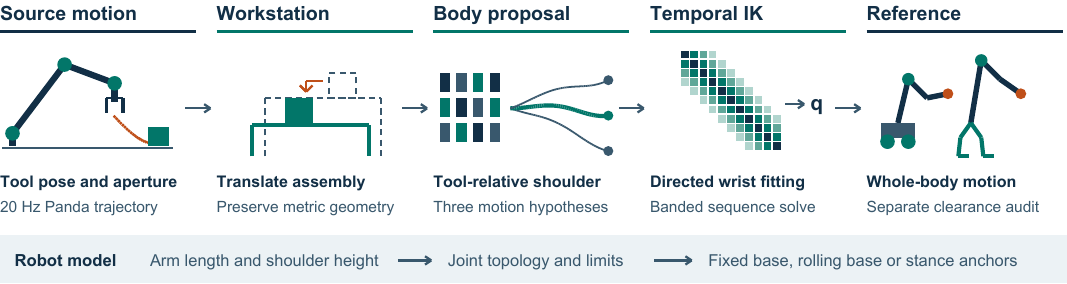}
\caption{A geometric rule translates the assembly and tool path. A shared model proposes body motion relative to the tool. Robot kinematics and temporal IK realize a whole-body reference. The optional approach and return refinement fixes the operation samples.}
\label{fig:pipeline}
\end{figure*}

\section{Method}
\subsection{What is transferred}
Figure~\ref{fig:pipeline} summarizes the inference procedure. Let $T_t=(R_t,p_t)$ denote the calibrated source tool pose at time $t$, $a_t$ the gripper opening and $r$ the target morphology. A constant tool-to-wrist calibration per embodiment specifies the requested wrist position $w_t$ and orientation $U_t$. We retain the direction of the gripper closing axis. Flipping that axis can preserve the approach direction while exchanging the intended sides of contact. We use identical targets across competing methods on the same robot and layout.

The output is a whole-body reference $q_{0:T}$ with preparation, manipulation and return intervals. The source clock and the manipulation duration are fixed. Gripper opening is mapped to a nominal hand posture. We evaluate the resulting finger contacts explicitly because this mapping does not establish a stable grasp.

\subsection{Workstation geometry}
We distinguish the original layout $O$, a horizontal adjustment $X$ used for diagnosis, and the ergonomic layout $E$. A common horizontal translation $d$ moves the interaction assembly, its target region and the associated tool trajectory within the supported tabletop footprint. We accept a shift only if it brings the horizontal center of the operating wrist envelope closer to the neutral shoulder and respects stationary obstacles. Fixed through-table fixtures and assemblies without admissible displacements retain their horizontal position. The table footprint, floor and robot installation stay fixed. For neutral shoulder $s$ and chain length $L_r$, we target the horizontal point $s_{xy}+L_r(0.72,-0.08)^\top$. We choose the translation placing the center of the wrist bounding box nearest this point in Euclidean distance. Candidates use a 5\,mm grid augmented by the domain boundaries and clipped target. We require $d_x\leq0$ in the workstation frame and filter by neutral posture and swept bounding boxes before selection. For an adjustable table, a vertical translation $b$ moves the tabletop and its contents together. Thus for every translated object point $x_t$ and corresponding tool point $p_t$,
\begin{equation}
 (x_t+[d^\top,b]^\top)-(p_t+[d^\top,b]^\top)=x_t-p_t.
\end{equation}
This preserves object dimensions, handle travel and relative motion. We check the swept footprint and initial clearances before inferring any trajectory.

With neutral shoulder height $H_r$ and arm-chain length $L_r$, define the preferred wrist-height interval
$I_r=[H_r-0.55L_r,H_r-0.15L_r]$. We choose the vertical displacement by minimizing
\begin{equation}
  \sum_{t\in\mathcal{O}} \omega_t\,
       {\rm dist}(w_{t,z}+b,I_r)^2
\end{equation}
over feasible table heights, where $\mathcal O$ denotes the operation. The operating frames and the subset with contact each receive half of the weighting mass when both are available. Ties favor the interval center. For adjustable platforms the nominal desk height lies between $\max(0.61,0.58H_r)$ and $\min(1.05,0.82H_r)$ in meters. These bounds are design choices. The fixed UR5e installation retains its original height. We use one neutral posture per robot across layouts, including a common right-arm adjustment for the two bipeds to clear low desks.

\subsection{Tool-conditioned body proposals}
A temporal network receives the tool trajectory and a morphology descriptor containing kinematic scales, joint information and platform type. Object meshes are used outside the network. The network predicts multiple possible body motions. In a tool-relative representation, a normalized shoulder displacement $u_t$ and a six-dimensional chest orientation code $c_t$ specify
\begin{align}
 \widehat{s}_t &= p_t+L_rR_t u_t,\\
 \widehat{R}^{\,\rm chest}_t &= R_t\,{\rm Rot6}(c_t).
\end{align}
The model also predicts arm joints and root motion cues. The shoulder representation allows different platforms to position their upper body relative to the same tool trajectory without sharing a joint ordering.

The frozen predictor uses six residual temporal convolution blocks of width 192 with dilations $(1,2,4,8,2,1)$. It generates three hypotheses per 16-node window. We match hypotheses across overlapping windows by assignment and fuse them using tapered weights. We choose a single hypothesis by its mean confidence over the operation. The three training seeds are evaluated separately. No selection uses the external scores.

\subsection{Training and supervision}
The predictor has 1,407,214 parameters. The development pipeline partitions recordings before window extraction. It allocates 152 source sequences to training and 26 to validation. The same source belongs to the same partition on every platform. Kinematic teacher solutions provide supervision for feasible body placements. We match the predicted hypotheses to teacher candidates before applying a robust regression loss. Additional terms penalize forward-kinematic error and temporal variation and train the candidate scores. Multiple inverse solutions can produce similar wrist paths. Candidate weights therefore do not define a unique ground-truth footstep sequence.

We use AdamW with a batch size of 64 for 1,600 updates. The first 320 updates use the wheeled model. Each target contributes 25,600 training draws over the full schedule. We retain the final checkpoint for each of three seeds (1301, 4271 and 8209). This schedule describes the fixed predictor. The workstation comparison does not establish a causal benefit from the wheeled initialization.

\subsection{Kinematic realization and temporal fitting}
We decode the proposal using each robot's actual joint chains. For the fixed arm the base transform is constant. For R1 Pro, the planar base motion is represented with steering and rolling coordinates. For a biped the pelvis and torso determine the shoulder pose subject to leg closure at the support anchors. The decoded shoulder can therefore differ from the proposed shoulder.

The initial arm configuration can have a reversed closing axis. We detect a discrepancy by forward kinematics relative to the directed target. After aligning the approach axes, we unwrap the signed twist $\phi_t$ about the target axis. If the mean of $\cos\phi_t$ is negative, we keep the original branch and form two more by continuing the full arm in opposite rotation directions. Each uses 24 Jacobian continuation steps and three endpoint corrections. Pose error, joint bounds, continuity and rates determine one branch for the sequence. Target axes remain fixed.

Let $f_p$ and $f_R$ be wrist forward kinematics. The wrist residual is
\begin{equation}
 e_t(q_t)=\begin{bmatrix} f_p(q_t)-w_t\\
 \ell\,{\rm Log}(U_t^\top f_R(q_t))^\vee \end{bmatrix},
 \quad \ell=0.126\ {\rm m/rad}.
\end{equation}
Writing $D^k$ for temporal differences in local coordinates, the sequence objective has the structure
\begin{align}
 \mathcal L =&\sum_t \big(\|e_t\|_{W_t}^2+\mathcal L_{\rm pose}(q_t)\big)
 +\sum_{k=1}^{3}\|D^k q\|_{V_k}^2 \nonumber\\
 &+\sum_{k=1}^{2}\|D^k(q\ominus q^{\rm prior})\|_{B_k}^2 .
\end{align}
Here $q^{\rm prior}$ is the decoded initialization. The first difference uses relative rotations through the logarithm map. We take higher differences of these local increments. For coordinate $i$ with speed scale $v_i$ and timestep $\Delta t=0.05$\,s, the residual multipliers before squaring are
\begin{equation}
  \frac{\alpha_k}{v_i\,\Delta t^k\,4^{k-1}},\qquad
  \frac{\beta_k}{v_i\,\Delta t^k\,4^{k-1}},
\end{equation}
with $\alpha=(0.012,0.006,0.003)$ for absolute motion and $\beta=(0.009,0.004)$ for corrections. A hinge penalty activates at 80\% of the speed scale. These soft terms permit violations that we measure independently.

The pose terms tether the solution to the proposed body configuration. The temporal terms penalize rapid variations both in the motion and in its correction. We use 12 banded Gauss--Newton iterations. Third differences touch four consecutive nodes. Consequently the normal matrix has block half-bandwidth three, allowing a solve linear in trajectory length at fixed block size. Neither hard collision avoidance nor full dynamic feasibility is guaranteed during manipulation.

A separate optional refinement connects preparation and return to the operation with environment distances and fixed operation samples. When support has moved, the return respects the new support anchors. We report its cost separately and keep the raw operation as the primary comparison.

\section{Evaluation Design}
\subsection{Tasks and platforms}
Our recordings cover robot manipulation benchmarks and generated variants \cite{robomimic,libero,mimicgen}. Six tabletop and eight kitchen tasks each provide single-arm Panda trajectories (Table~\ref{tab:pool}). The targets are Unitree G1 with Dex3, Agibot A3 Ultra with 16 joints per hand, Galaxea R1 Pro and UR5e with a 2F-85 gripper. We report each robot separately.

\subsection{Source selection and pairing}

Before sampling we froze the three Arm2Body checkpoints, models, initial poses, calibrations, original comparators and scoring code. We subsequently added PyRoki and LEGATO to the same examples. We exclude previous Arm2Body evaluation sets by identifier and trajectory hash. An earlier survey inspected source contacts across the collection.

From 1,220 trajectories we exclude 554 project exposures (including initial-state use), 57 predecessor examples and 108 reserved sequences, leaving 501 candidates (Table~\ref{tab:pool}). We rank candidates by a salted hash of task and trajectory and take five per eligible task. External model exposure is unknown.

\begin{table}[t]
\centering
\caption{Source inventory before confirmation. The last column counts candidates remaining after project exclusions.}
\label{tab:pool}
\footnotesize
\begin{tabular}{lrr}
\toprule
Task & Recorded & Eligible\\
\midrule
Lift & 200 & 93\\
Can & 200 & 78\\
Square & 200 & 108\\
Stack & 10 & 0\\
Stack Three & 10 & 0\\
Tool Hang & 200 & 105\\
Close drawer, then place bowl & 50 & 27\\
Close drawer & 50 & 17\\
Put bowl in drawer & 50 & 19\\
Store butter, then close drawer & 50 & 6\\
Open drawer & 50 & 7\\
Stack bowls & 50 & 18\\
Put pan on stove & 50 & 18\\
Turn stove switch & 50 & 5\\
\midrule
Total & 1,220 & 501\\
\bottomrule
\end{tabular}
\end{table}

We evaluated 20 recordings from Lift, Can, Square and Tool Hang first. These had no previous training or evaluation use in the audited projects. After inspecting this group we extended the evaluation to 40 kitchen recordings that had been held out within Arm2Body and its predecessors. A separate project's manifests list 37 of these for training and three for validation. We found shared scene assets and no evidence that its weights, teachers or results informed Arm2Body. We kept the algorithm and sampling rule fixed, locked all 60 identities before the extension, and reused the original 20 results. These recordings test new demonstrations of known tasks.

We verify paired initial poses, orientations, aperture and timing. Operation targets differ only by translation, with a residual below $1.2\times 10^{-7}$\,m after Whole-Body UMI resampling.

Both stacking tasks exhausted their ten human recordings. For each we sample five previously unused rollouts from a MimicGen $D_0$ pool of 1,000. The clock (20\,Hz), Panda gripper geometry, tabletop height (0.80\,m) and block sizes match the corresponding source. Block configurations differ but human motion segments may recur \cite{mimicgen}. We exclude these rollouts from human results.

The primary comparison uses $E$, with $O$ as the paired control. We average seeds within source and sources within task. Tasks and robot models receive equal weight. In 20,000 bootstrap draws we resample tasks and then sources within tasks, preserving pairing across methods, robots and layouts. Intervals are pointwise 95\% percentile intervals. We keep failures in the denominator.

\subsection{Generators and comparison scope}
The shared 20\,Hz time grid includes 128 preparation intervals, the original operation, and 86 return intervals. The primary comparison scores the native operation before any optional bridge. For the hand audit we map source aperture to the same nominal finger configuration across generators. The inactive arm is neutral where available. Whole-Body UMI instead receives a neutral left-hand condition.

\textit{Mink-200} uses differential IK at 200\,Hz with DAQP on the target model. We use Mink v0.0.13 with wrist position and rotation costs of 5 and 1, Levenberg--Marquardt damping of 1, QP damping of 0.1, posture cost of 0.1, joint and velocity limits, and soft foot, trunk and center-of-mass tasks for bipeds. On R1 Pro we check rolling consistency separately. \textit{Neutral-Full} starts from the neutral configuration and retains temporal fitting. This removes the proposed support plan and shoulder and torso guidance along with the learned initial pose. \textit{Whole-Body UMI} uses the official G1 generator with a neutral history, a neutral unused hand and its 30\,Hz interface. Its conditioning removes initial horizontal offsets. We therefore report a window-relative diagnostic alongside world error. We never register the output to the requested trajectory after generation.

\textit{PyRoki.} We use the upstream toolkit (388e43e1) with JAXLS (50a58be8) to optimize all 20\,Hz samples jointly, starting at neutral. The wrist term uses a rigid-transform logarithm with position and orientation multipliers of 10 and 1. Posture, first differences and five-point acceleration use multipliers of 0.01, 1 and $0.1/\Delta t^2$ for the respective unscaled terms. An additional unit-weight term anchors the first posture. We include joint and velocity limits and impose neutral stance foot poses or wheel rolling constraints as applicable. No inertial support test is optimized directly. We verified forward kinematics on 16 configurations per platform against MuJoCo. We use the CPU CHOLMOD backend on all four robots. All outputs count, including the 12, 8, 37 and 2 runs out of 60 at $E$ reaching the 100-iteration cap on G1, A3, R1 and UR5e, respectively.

\textit{LEGATO.} We adapt the released hierarchical IK implementation (a592fcc5) at 100\,Hz. UR5e and R1 Pro use the flexible IK solver. For G1 and A3 we follow the fixed-leg design used for GR-1 in LEGATO \cite{legato}. The torso adapter fixes the root and legs, uses seven right-arm and three waist joints, preserves the waist secondary task and omits the absent head target. We evaluate the kinematic solver only. A preliminary biped extension with movable legs frequently rejected entire steps during nonlinear foot closure. We exclude that extension and its diagnostic fallback from competitive comparisons. The fixed-leg comparison measures the complete systems with different available degrees of freedom.

\textit{Other interfaces.} Whole-Body UMI uses the released model and inference code (1a5ec172). For OpenTrajBooster (1e098c42) we verified a Worker artifact but could not verify a matching official Manager checkpoint. We record all 140 G1 inputs across the two layouts and both cohorts as unavailable. No local retraining or surrogate score enters the comparison.

The added adapters were fixed using synthetic checks and development examples before their respective runs. They are retrospective comparisons on a shared evaluation set. We make no claims about the full policy stacks or specially tuned versions of these libraries.

\subsection{Endpoints}
For an operation of $n$ frames let $d_t$ be wrist position error in millimeters and $\theta_t$ geodesic orientation error in degrees. The fraction of frames meeting both tolerances is
\begin{equation}
 \arr=\frac{1}{n}\sum_t {\bf 1}[d_t\leq20\ \land\ \theta_t\leq5].
\end{equation}
For comparator $b$ we estimate the within-layout difference $D_b(L)=\arr_{\rm ours}(L)-\arr_b(L)$ and its change $D_b(E)-D_b(O)$. We compute the analogous contrasts for continuous errors. Pairing by source preserves the dependence between layouts and methods.

We quantify smoothness with joint jerk on a common 20\,Hz grid. We compute root-mean-square third differences divided by $\Delta t^3$ on body joint angles, excluding the fingers. We report base rolling separately. Joint sets differ across platforms. We define elbow extension as a shoulder--elbow--wrist flexion angle below $20^\circ$. We show both whole-operation scores and paired comparisons on time spans where both methods reach the target. The latter can omit difficult examples. We also report elbow extension because low jerk alone can reward immobility.

The geometric audit evaluates intersections, joint limits and velocity on a 200\,Hz reconstruction. We distinguish preparation, operation and return. For bipeds we check stance foot motion, projected center of mass and inertial wrench feasibility with no external hand load. We track horizontal drift from the start of each continuous stance interval, using sole points within 2\,mm of the ground and a 2\,mm drift limit. For the mobile base we accumulate absolute lateral and rolling residuals per wheel and check the worst wheel. The percentage of supported frames and the fraction of complete sequences passing all support checks answer different questions.

Each hand contact request specifies a source frame, object link and contact role. The geometric criterion uses the assigned side, a gap up to 3\,mm, penetration up to 2\,mm and a witness point within 6\,mm. A separate functional criterion allows different fingers with one-to-one assignments. It checks normals within $45^\circ$, normal offsets within 3\,mm and a tangential radius of 8\,mm, extended by up to 6\,mm along sliding motion. Opposing contacts must occur simultaneously on separate branches. Hand acceptance requires 90\% precision and recall, 80\% recall in every event and 80\% bilateral coverage when requested. The functional check additionally allows at most one frame of onset or release error. All are reference-level diagnostics. None measures closed-loop task completion.

\section{Results}
\begin{table*}[t]
\centering
\caption{Human recordings at original ($O$) and adapted ($E$) workstations. Operation metrics include wrist errors, arrival within 20\,mm and $5^\circ$, joint jerk $J$ (rad/s$^3$), elbow extension and frame-level unloaded support. Time is median warm CPU wall time before bridge refinement. Dashes denote inapplicable metrics or omitted averages.}
\label{tab:main}
\footnotesize\setlength{\tabcolsep}{3.9pt}
\begin{tabular}{llrr rrr rrrr}\toprule
& &\multicolumn{2}{c}{Original $O$} &\multicolumn{7}{c}{Adapted $E$}\\
\cmidrule(lr){3-4}\cmidrule(lr){5-11}
Robot & Method & mm & Arrival (\%) & mm & deg & Arrival (\%) & $J$ & Ext.\ (\%) & Supp.\ (\%) & Time (s)\\\midrule
G1 & \textbf{Arm2Body} & 33.50 & 51.21 & 2.32 & 0.84 & 97.50 & 42.09 & 14.94 & 92.60 & 6.81\\
 & Neutral-Full & 208.81 & 9.04 & 18.64 & 4.73 & 76.45 & 25.98 & 35.23 & 85.89 & 6.88\\
 & Mink-200 & 154.08 & 0.44 & 47.03 & 4.36 & 25.90 & 85.17 & 77.35 & 64.35 & 21.65\\
 & PyRoki & 21.62 & 19.57 & 3.22 & 2.62 & 91.53 & 0.46 & 3.50 & 12.21 & 300.06\\
 & LEGATO-Torso & 218.14 & 5.68 & 69.61 & 3.94 & 56.11 & 264.97 & 34.95 & 92.36 & 12.95\\
 & WB-UMI & 328.24 & 0.00 & 168.34 & 6.41 & 0.00 & 21.46 & 1.25 & 2.97 & 131.87\\
\midrule
A3 Ultra & \textbf{Arm2Body} & 1.12 & 99.16 & 1.34 & 0.57 & 99.03 & 14.85 & 13.92 & 96.88 & 7.47\\
 & Neutral-Full & 91.72 & 23.50 & 19.99 & 7.67 & 60.73 & 21.76 & 65.32 & 90.09 & 7.28\\
 & Mink-200 & 85.68 & 6.83 & 33.55 & 4.06 & 37.66 & 59.65 & 68.26 & 89.00 & 24.86\\
 & PyRoki & 2.30 & 84.08 & 2.09 & 1.92 & 95.00 & 0.40 & 7.34 & 5.19 & 271.37\\
 & LEGATO-Torso & 72.82 & 42.12 & 52.79 & 4.00 & 67.23 & 233.47 & 42.56 & 89.78 & 12.85\\
\midrule
R1 Pro & \textbf{Arm2Body} & 9.05 & 79.96 & 6.56 & 2.23 & 94.18 & 24.36 & 73.02 & 99.82 & 3.87\\
 & Neutral-Full & 62.62 & 37.94 & 23.16 & 4.61 & 76.81 & 30.55 & 58.49 & 97.61 & 3.92\\
 & Mink-200 & 5.17 & 99.78 & 3.28 & 0.95 & 99.84 & 19.05 & 12.73 & 97.25 & 12.93\\
 & PyRoki & 48.85 & 31.75 & 20.52 & 7.28 & 70.18 & 0.50 & 64.35 & 100.00 & 107.78\\
 & LEGATO-IK & 1.92 & 97.33 & 1.21 & 0.09 & 98.68 & 51.72 & 86.69 & 95.85 & 12.38\\
\midrule
UR5e & \textbf{Arm2Body} & 1.09 & 98.85 & 1.09 & 0.41 & 98.96 & 7.63 & 1.33 & --- & 2.69\\
 & Neutral-Full & 6.63 & 75.60 & 6.80 & 6.31 & 72.03 & 7.94 & 1.40 & --- & 2.73\\
 & Mink-200 & 3.83 & 98.84 & 3.82 & 1.24 & 98.83 & 10.62 & 0.38 & --- & 6.95\\
 & PyRoki & 6.79 & 89.20 & 6.54 & 4.26 & 89.98 & 1.40 & 0.89 & --- & 3.07\\
 & LEGATO-IK & 1.09 & 98.46 & 1.11 & 0.01 & 98.48 & 17.17 & 2.03 & --- & 4.94\\
\midrule
Mean & \textbf{Arm2Body} & 11.19 & 82.29 & 2.83 & 1.01 & 97.42 & --- & --- & --- & ---\\
 & Neutral-Full & 92.45 & 36.52 & 17.15 & 5.83 & 71.51 & --- & --- & --- & ---\\
 & Mink-200 & 62.19 & 51.47 & 21.92 & 2.65 & 65.56 & --- & --- & --- & ---\\
 & PyRoki & 19.89 & 56.15 & 8.09 & 4.02 & 86.67 & --- & --- & --- & ---\\
\bottomrule\end{tabular}\end{table*}
\begin{figure*}[t]
\centering
\includegraphics[width=\textwidth]{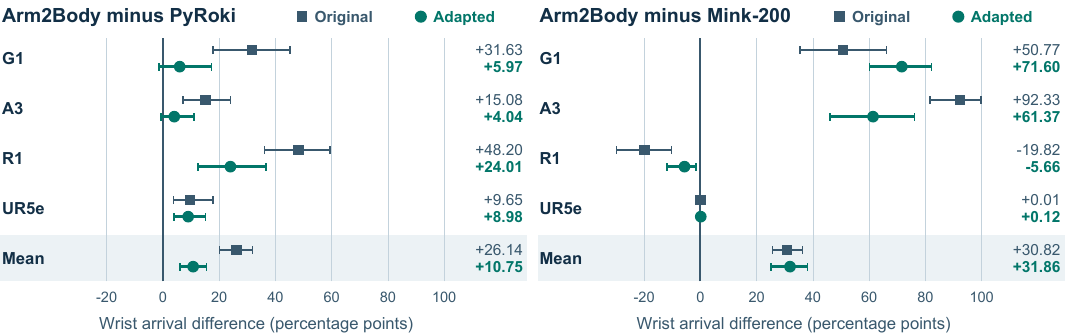}
\caption{Paired wrist arrival differences on the human set with pointwise 95\% intervals. Positive values favor Arm2Body. The shift from square to circle measures the change in advantage after workstation adaptation. The mean weights robots equally.}
\label{fig:paired}
\end{figure*}

\subsection{What remains after layout adaptation?}
Table~\ref{tab:main} compares 480 robot--layout--demonstration conditions. With the same adapted station, Arm2Body achieves a mean wrist error of 2.83\,mm and $1.01^\circ$. Arrival is 95.31\% for the initial 20 tabletop recordings and 98.48\% for the 40 kitchen recordings. The overall mean arrival fraction is 97.42\%, compared with 86.67\% for PyRoki, 71.51\% for Neutral-Full and 65.56\% for Mink. Table~\ref{tab:diff} gives paired differences. Against PyRoki, Arm2Body wins 44 demonstrations, ties seven and loses nine when we first average arrival over the four robots. At the original stations the corresponding counts are 57, one and two.

\begin{table}[t]
\centering\footnotesize
\caption{Arm2Body arrival advantage in percentage points over each four-model comparator on human recordings. Change is $D_b(E)-D_b(O)$. Brackets are paired 95\% intervals.}
\label{tab:diff}
\setlength{\tabcolsep}{3pt}
\begin{tabular}{lrrr}\toprule
Comparator & $D_b(O)$ & $D_b(E)$ & Change\\\midrule
PyRoki & 26.14 & 10.75 & $-15.39$\\
& [20.10,31.90]&[6.14,15.45]&$[-21.11,-9.46]$\\
Mink-200 &30.82&31.86&$+1.04$\\
&[25.59,36.32]&[25.16,38.11]&$[-9.43,10.42]$\\
Neutral-Full &45.78&25.91&$-19.86$\\
&[39.47,51.81]&[16.82,35.41]&$[-26.79,-12.36]$\\
\bottomrule\end{tabular}
\end{table}

Moving from $O$ to $E$ increases mean arrival by 15.13 points for Arm2Body and 30.52 points for PyRoki. The gain for Neutral-Full is 34.99 points. This reduces the advantage of the learned system over the neutral-start solver by 19.86 points. Guidance still helps on all four platforms in the point estimates. This comparison bundles the initial posture, shoulder and torso guidance, and the support plan. It cannot isolate the effect of a particular network output.

\subsection{Which platforms benefit?}
Figure~\ref{fig:paired} shows that the choice of baseline changes the conclusion. For the two bipeds at $E$, the Arm2Body advantage over Mink is 71.60 and 61.37 points. Against PyRoki it is only 5.97 points on G1 (95\% interval $[-1.29,17.21]$) and 4.04 on A3 ($[-0.70,10.96]$). Neither biped comparison with PyRoki resolves a difference in arrival on its own.

The largest gain over PyRoki at $E$ occurs on R1 Pro. We estimate a gain of 24.01 points with an interval of $[12.42,36.57]$. Yet Arm2Body trails Mink by 5.66 points and LEGATO-IK by 4.50 points on this robot. Arm2Body also places the R1 elbow within $20^\circ$ of extension for 73.02\% of operation frames. On the UR5e, the difference from Mink is just 0.12 points $[-0.45,0.71]$. A single ranking would hide these differences.

Comparing Arm2Body with fixed-leg LEGATO-Torso gives an advantage on both bipeds. On G1 the estimate is 41.39 points $[28.35,54.23]$. On A3 the estimate is 31.81 points $[19.60,43.72]$. In the fixed-leg runs, the arm remains still during 41.72\% and 30.74\% of moving-target intervals, respectively. At saturation, the hierarchical solver can return a zero task scale even with a normal exit status. This observation concerns the tested adapter and limits any interpretation in terms of leg mobility alone.

On G1, Whole-Body UMI obtains 168.34\,mm world wrist error and no frames meeting both wrist tolerances. Measuring palm displacement relative to the start of each 40-frame window gives 24.58\,mm for Whole-Body UMI and 1.57\,mm for Arm2Body. The world result reflects the mismatch between relative conditioning and the absolute placement requirement.

\begin{table}[t]
\centering\footnotesize
\caption{Jerk on shared four-frame arrival windows at $E$. Each comparator has its own subset of $n$ sources. A denotes Arm2Body.}
\label{tab:jerk}
\setlength{\tabcolsep}{4pt}
\begin{tabular}{lrrr rrr}\toprule
&\multicolumn{3}{c}{A vs.\ PyRoki}&\multicolumn{3}{c}{A vs.\ Mink-200}\\
\cmidrule(lr){2-4}\cmidrule(lr){5-7}
Robot & $n$ & A & PyRoki & $n$ & A & Mink\\\midrule
G1 & 58 & 6.49 & 0.43 & 53 & 6.43 & 60.17\\
A3 Ultra & 60 & 5.14 & 0.40 & 47 & 5.82 & 39.38\\
R1 Pro & 53 & 4.89 & 0.46 & 60 & 5.78 & 17.91\\
UR5e & 60 & 3.67 & 0.98 & 60 & 4.05 & 10.60\\
\bottomrule\end{tabular}
\end{table}

\subsection{Smoothness, support and computation}
PyRoki has lower joint jerk on every robot. The gap persists on spans where both methods reach the target (Table~\ref{tab:jerk}). On G1 these spans yield 6.49\,rad/s$^3$ for Arm2Body and 0.43 for PyRoki. Against Mink, Arm2Body produces smoother motion on common spans on all four robots. The result can change on the complete operation. On G1 the four tabletop tasks give 111.82 versus 53.12 for Arm2Body and Mink, whereas the eight kitchen tasks give 7.22 versus 101.19. Thus the task mix influences the appearance of a smoothness advantage.

Support checks favor a different solution. On G1 and A3, 92.60\% and 96.88\% of Arm2Body operation frames pass the unloaded support test, compared with 12.21\% and 5.19\% for PyRoki. Requiring every operation frame to pass reduces the Arm2Body fractions to 35.56\% and 56.11\% of trajectories. Fixing a stance foot pose alone cannot certify balance. For R1, the Mink lateral slip estimate is 10.41\,mm at native frequency and 55.41\,mm after reconstruction from 20\,Hz samples. Sampling and the accumulation of small wheel errors both matter.

Table~\ref{tab:main} reports the median of source-level warm wall times, including input preparation and generation but excluding first compilation, audit and the optional bridge. Each solver runs on CPU. PyRoki uses synchronized JAX outputs. On G1 the medians are 6.81\,s for Arm2Body and 300.06\,s for PyRoki. On A3 they are 7.47 and 271.37\,s. The ratios of approximately $44\times$ and $36\times$ apply to these configurations. UR5e takes 2.69 versus 3.07\,s. Solver rates, iteration budgets and machine load differ, and LEGATO-Torso ran at low scheduling priority. The timings describe offline generation.

\begin{table}[t]
\centering\footnotesize
\caption{Separate MimicGen supplement. Wrist arrival (\%) at $E$ on ten generated stacking rollouts. These data contribute to none of the human means or intervals.}
\label{tab:supp}
\setlength{\tabcolsep}{3.3pt}
\begin{tabular}{lrrrrr}\toprule
Method & G1 & A3 & R1 & UR5e & Mean\\\midrule
Arm2Body & 95.57 & 96.08 & 97.67 & 93.66 & 95.75\\
Mink-200 & 49.19 & 63.22 & 100.00 & 100.00 & 78.10\\
Neutral-Full & 87.46 & 81.56 & 98.09 & 63.43 & 82.63\\
PyRoki & 93.39 & 91.16 & 63.90 & 79.86 & 82.08\\
\bottomrule\end{tabular}
\end{table}
\subsection{Generated stacking rollouts}
The two stacking tasks allow us to test different object configurations despite the lack of unused human recordings. Arm2Body reaches 95.75\% of requested poses at $E$ (Table~\ref{tab:supp}). The paired difference from PyRoki is 13.66 points $[6.28,19.11]$ before rounding the means. Fixed-leg LEGATO-Torso reaches 72.68\% on G1 and 83.72\% on A3. The small generated sample and possible reuse of human segments limit the scope of this result.

\begin{figure*}[t]
\centering
\includegraphics[width=.95\textwidth]{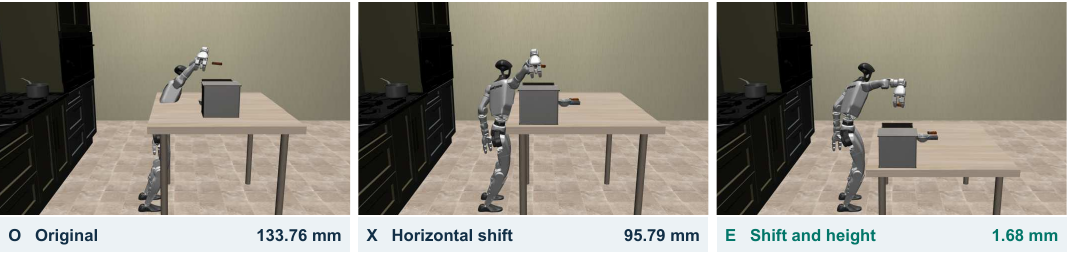}
\caption{G1 at 4.705\,s into the same development operation. The table is 900\,mm high in $O$ and $X$ and 610\,mm in $E$. Numbers below each panel give wrist position error. The torso intersects the table by 146.13, 5.53 and 0\,mm, respectively. In $E$ the index finger still intersects the butter container by 2.98\,mm.}
\label{fig:layouts}
\end{figure*}

\subsection{Mechanism checks on development data}
The following examples informed design and are excluded from confirmation. Figure~\ref{fig:layouts} illustrates the effect of separating horizontal and vertical adjustment. Across 14 development demonstrations on G1, moving only the assembly improves wrist error from 28.22 to 9.96\,mm, yet increases elbow extension from 30.53\% to 41.59\%. Adjusting the height as well reduces error to 1.52\,mm and extension to 17.34\%. The height change can alter posture even when horizontal distance is already small.

The teacher reversed the directed closing axis on eight of 14 original-layout UR5e demonstrations. Across the three seeds these 24 references had a mean orientation error of $113.50^\circ$ after the original fit. Directed initialization reduced it to $0.14^\circ$ and raised arrival from zero to 100\% on this subset. The other 144 references across all four models were unchanged. This isolates a failure in choosing an initial orientation for a directed target.

With identical bidirectional smoothing on shifted stations, temporal IK reduced jerk relative to framewise IK by 106.42\,rad/s$^3$ on G1 and 16.21 on A3. Temporal fitting alone achieved 28.10 and 4.36\,rad/s$^3$, respectively.

\section{Limitations}
\begin{table}[t]
\centering\footnotesize
\caption{Human set at $E$ (\%). Geometric, functional and simultaneous opposing contact recall for Arm2Body. Clear is full-path compliance at 2\,mm before bridge refinement (including table posts).}
\label{tab:contact}
\begin{tabular}{lrrrr}\toprule
Robot & Geom. & Func. & Both & Clear\\\midrule
G1 & 6.17 & 14.83 & 0.10 & 0.00\\
A3 Ultra & 19.05 & 18.04 & 2.76 & 0.00\\
R1 Pro & 64.26 & 61.01 & 80.03 & 0.00\\
UR5e & 68.93 & 58.17 & 87.88 & 20.56\\
\bottomrule\end{tabular}
\end{table}

\textit{Wrist accuracy and contact.}
The wrist constrains a rigid hand frame. It does not specify where individual fingers should lie on an object. On G1, geometric contact recall is 6.17\% and rises only to 6.64\% when conditioned on accurate wrist frames. Functional recall is 14.83\% on G1 and 18.04\% on A3 (Table~\ref{tab:contact}). A scalar gripper opening cannot describe the many finger configurations available to these hands. The disagreement is especially consequential for opposing contacts.

\textit{Clearance and execution.}
Only 37 of 720 human-set Arm2Body trajectories at $E$ stay within 2\,mm penetration over the entire path, including the table posts. The optional bridge increases this to 132. Including it raises the median times to 25.75, 20.08, 14.80 and 6.65\,s on G1, A3, R1 and UR5e, respectively. Its fixed operation nodes preserve wrist accuracy but prevent it from removing collisions already present there. On G1 and A3 all 180 trajectories per robot show a joint position violation somewhere after 200\,Hz reconstruction despite feasible 20\,Hz position samples. Nine human and one generated Whole-Body UMI trajectories have unresolved auxiliary post checks, which count as failures.

No Arm2Body trajectory at $E$ in the human set meets all the hand, clearance, joint, velocity and applicable support requirements together, either before or after the bridge. The evaluation uses kinematic references and unloaded support estimates. It does not measure closed-loop balance, grasp forces, object transport or hardware safety.

\section{Conclusion}
Arm2Body transfers motion from a single arm to robots with three support topologies. A matched workstation narrows the accuracy gap to PyRoki. On bipeds we obtain accurate wrist motion and shorter CPU runtimes, while PyRoki produces smoother motion. The low rate of opposing contacts points to a concrete next step. Finger motion must follow the object surface as the wrist moves.

\end{document}